\documentclass{article}

\usepackage[dblblindworkshop, final]{neurips_2026}
\usepackage{graphicx}
\usepackage{amsmath}
\usepackage{booktabs}
\usepackage{multirow}
\workshoptitle{AI Foundations for Power Grids: From Models to Deployment at Scale}

\usepackage[utf8]{inputenc} 
\usepackage[T1]{fontenc}    
\usepackage{hyperref}       
\usepackage{url}            
\usepackage{booktabs}       
\usepackage{amsfonts}       
\usepackage{nicefrac}       
\usepackage{microtype}      
\usepackage{xcolor}         

\title{Spatio-Temporal GraphSAGE Framework for Generalizable Power Grid Representations}

\author{%
  Liana Toderean$^{1}$,
  Tudor Cioara$^{1}$\thanks{Corresponding author: \texttt{tudor.cioara@cs.utcluj.ro}} , \
  Vasilis Michalakopoulos$^{2}$, \\
  \textbf{Elissaios Sarmas$^{2}$,
  Ionut Anghel$^{1}$} \\[0.5em]
  $^{1}$Distributed Systems Research Laboratory, Computer Science Department, \\
  Technical University of Cluj-Napoca, Cluj-Napoca, Romania \\
  $^{2}$Decision Support Systems Laboratory, School of Electrical \& Computer Engineering, \\
  National Technical University of Athens, Athens, Greece
}

\begin{document}

\maketitle

\begin{abstract}
  To address the need for generalizable representation in foundational grid models, we propose a heterogeneous GraphSAGE framework that learns tokens for grid elements representation by combining temporal behaviour and physical attributes with network context obtained through edge message passing. The model is jointly trained with multiple objectives to encourage general-purpose representations, and is evaluated on multi-horizon forecasting and state estimation. Across two ACTIVSg grids, the model achieves in most cases performance comparable to task specific baselines while supporting zero-shot transfer to an unseen grid. The results suggest that the learned representations can be applied across tasks and topologies, but their quality on unseen grids needs further evidence.
\end{abstract}

\section{Introduction}
\label{introduction}

The fundamental objective of power grid operation is to ensure the reliable, secure and economically efficient delivery of electrical energy [1]. Developing analytical models capable of generalizing across diverse grid architectures remains a significant challenge, necessitating robust methodologies that produce reusable representations for varied downstream applications [2]. 

To bridge this gap, we introduce a novel framework designed to construct universal, transferable embeddings for power grid components. Our primary contribution to the field is a unified heterogeneous graph formulation that seamlessly integrates high-dimensional dynamic timeseries data with static physical properties and spatial topology within a singular representation. To process this structure, we propose a two-stage token architecture that combines a shared transformer-based temporal encoder with a heterogeneous message-passing mechanism to aggregate localized topological context. Furthermore, a multi-objective joint training strategy is introduced, incorporating forecasting, reconstruction, and both static and dynamic contrastive losses, to compel the model to learn foundational grid properties. Moreover, connecting static attributes in absolute physical units, enables robust transferability and deployment across entirely different power grid configurations, as the proposed methodology ensures semantic consistency across disparate systems.

\section{Methods}
\label{methods}

The main objective of the spatio-temporal grid GraphSAGE (ST-GGS) framework is to learn general representation of individual power grid elements. Each element is represented as a token derived from their observed history, static attributes, and local network neighborhood, depending on the available information. These representations are learned through a combination of self-supervised and forecasting objectives, encouraging the model to encode general properties of grid elements into tokens that are transferable across different grid configurations and tasks.

\begin{figure}[h]
    \centering
    \includegraphics[width=0.65\linewidth, trim=0 10.5cm 0 10.4cm, clip]{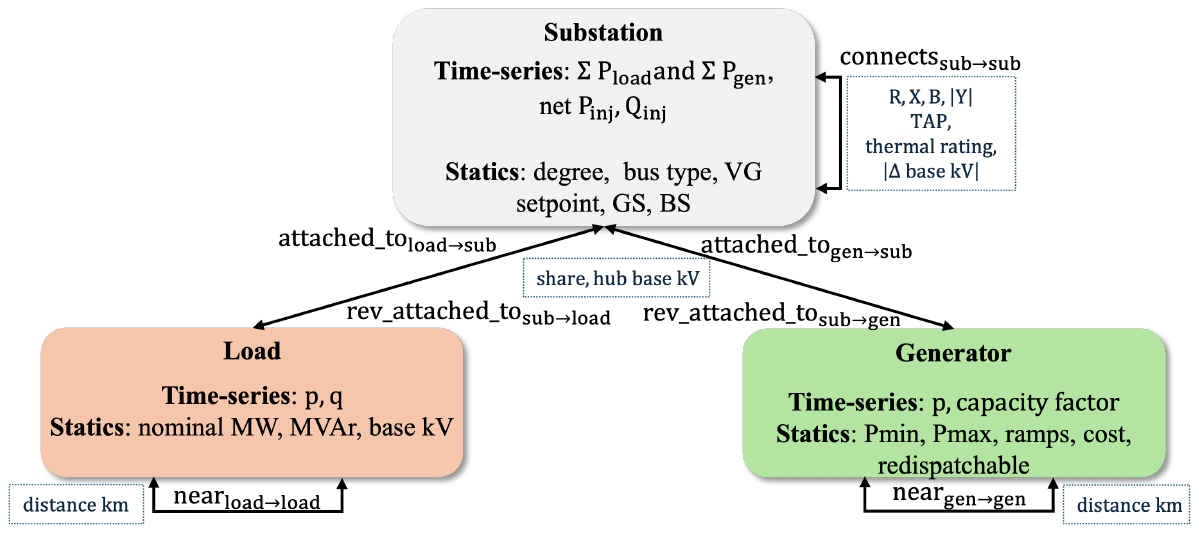}
    \caption{Heterogeneous grid graph structure where nodes and edges include both dynamic timeseries data and static physical attributes with multiple node types and relations}
    \label{fig:graph_structure}
\end{figure}

\paragraph{Graph structure}
The graph is defined to represent the physical structure of the power grid whilst capturing both static and dynamic node characteristics (Figure \ref{fig:graph_structure}). 
Each node contains dynamic features, representing its hourly measurements and static features, describing physical properties.
Substations' dynamic features are derived from the aggregated injections of their attached devices. The nodes are connected through several relation types that reflect both electrical and spatial structure and static attributes use absolute physical units for consistency across grids.

\begin{figure}[h]
    \centering
    \includegraphics[width=1\linewidth, trim=0.2cm 12cm 0.5cm 12cm, clip]{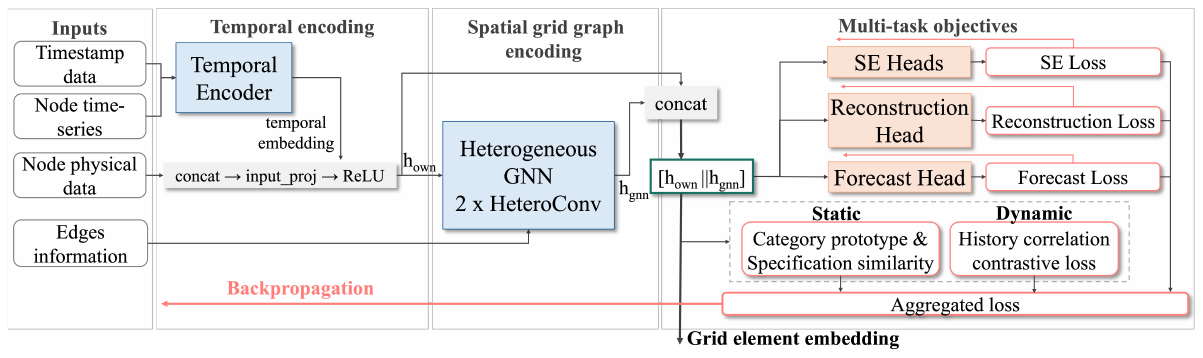}
    \caption{Spatio-temporal grid GraphSAGE architecture overview}
    \label{fig:arch_overview}
\end{figure}

 \paragraph{Architecture overview} The grid element token is generated in two stages (Figure \ref{fig:arch_overview}).  First, a representation which describes each individual element is generated by encoding the historical measurements using temporal encoders and concatenating with the static physical characteristics of the element. In the second stage, the relations between elements are captured by exchanging information between neighbors. 
The temporal encoder has a transformer-based architecture and it is shared between elements of the same type. The positions selected by the masking strategy are replaced by a learned mask token and it uses sinusoidal positional encoding.  Hour, day-of-week, and day-of-year are provided as sine–cosine calendar features at each timestep. Two transformer layers produce temporal representations, which are summarized by concatenating mean and final-step pooling. This summary is fused with the element’s static physical attributes to form $h_{own}$, ensuring that temporal behaviour is captured in the context of the element’s physical characteristics. 

GraphSAGE is used for graph message passing [3], extended with edge attributes (similar to [4]). The nodes send messages ${m}^{r}_{u \rightarrow v}$ to neighbors built from their information and connecting edge characteristics using a learned multi-layer perceptron (MLP) message network trained for each relation type $\phi_r$. A node aggregates the received messages for each relation separately ${agg}^{r}_{v}$: 

\begin{equation}\label{eq:message}
  \mathbf{m}^{r}_{u \rightarrow v} = \phi_r\!\left(\left[\, \mathbf{h}_u \,;\, \mathbf{e}_{uv} \,\right]\right),
  \mathbf{agg}^{r}_{v} = \frac{1}{|\mathcal{N}_r(v)|} \sum_{u \in \mathcal{N}_r(v)} \mathbf{m}^{r}_{u \rightarrow v}
\end{equation}




Averaging keeps the aggregation independent of the number of neighbors and allows a sampled subset of neighbors to provide a reliable estimate of the subgraph, enabling efficient training without processing the entire graph. 
The element representation is updated by combining its individual representation with the aggregated messages, using separate learned transformations for each relation. The resulting relation outputs are averaged and passed through ReLU, keeping the representation independent of the number of relations. This process is repeated for K layers, making each representation depend only on its K-hop neighborhood. The element’s final token concatenates its individual representation with the output of the final message-passing layer, allowing predictions to rely on the element’s own history when neighborhood information is limited.
The model is jointly trained with multiple objectives to encourage learning general representations for the grid elements. A forecasting head predicts future measurements from the element’s token, allowing flexible prediction horizons, whilst a reconstruction head recovers masked measurements, directly supervising the temporal representation. Additionally, state estimation (SE) heads predict the substation voltage magnitude and the angle differences across each line. The static contrastive term groups elements of the same category, while a dynamic term aligns elements with similar temporal behaviour.


\section{Results and discussion}
\label{res_discussion}

The datasets used for the evaluation of the proposed ST-GGS method are from the US synthetic grids ACTIVSg2000 (1350 loads, 109 renewable) and ACTIVSg10k (4899 loads, 634 renewable) with one full year of hourly timeseries data for load and renewable generation [5,6]. The datasets do not include conventional generation timeseries which are derived hourly by scaling each dispatchable unit’s case-file operating point to meet residual demand, limited by $[P_{\min},P_{\max}]$. It is iteratively rebalanced to obtain a feasible operating point. AC power flow is then solved using Newton-Raphson with distributed slack weighted by generator headroom, obtaining for each time step the $V_m$, used for the SE tasks (ACTIVSg2000 93.6 \% and ACTIVSg10k 100\% convergence) [7]. 
The timeseries from both datasets are split into chronological subsets for training (Jan-Aug), validation (Aug-Oct) and testing (Oct-Dec). The lookback window is L=168 hours which are partially masked during training forcing the model to learn representation from the neighbor information and physical data. The ST-GGS system was trained on an NVIDIA L40S GPU with 45 GB of VRAM, for 100 epochs using the four objectives described above, and a configuration that includes an additional Kirchhoff's Current Law (KCL) loss to consider power-balance consistency. 


\paragraph{Forecasting task} The performance for the forecasting task is presented in Table \ref{tab:forecasting_horizons}, in comparison with encoder-only transformers trained independently for each prediction horizon and element type on the same data splits, lookback and GPU. The transformer specialists (T) outperform on load forecasting for both grids and on ACTIVSg10k solar, while gaps are small for ACTIVSg2000 solar and wind and generally narrow at longer horizons. ST-GGS+KCL matches or exceeds specialists at H=24, 48 for solar and becomes competitive for wind, whilst on ACTIVSg10k wind, models remain similarly competitive, unlike the persistent solar gap. ST-GGS uses a single model across all horizons, requiring $\sim$3–6$\times$ less total training time than T whilst having comparable accuracy.

\begin{table}[h]
\centering
\caption{Forecasting performance and training time vs.\ specialist transformers across horizons}
\label{tab:forecasting_horizons}
\vspace{4pt}
\resizebox{\columnwidth}{!}{%
\begin{tabular}{cc|cc|cc|ccc|cc|cc|ccc}
\toprule
\multicolumn{2}{c|}{}
& \multicolumn{7}{c|}{\textbf{ACTIVSg2k}}
& \multicolumn{7}{c}{\textbf{ACTIVSg10k}} \\

\cmidrule(lr){3-9}
\cmidrule(lr){10-16}

Grid el. & H
& \multicolumn{2}{c|}{ST-GGS}
& \multicolumn{2}{c|}{ST-GGS+KCL}
& \multicolumn{3}{c|}{T}
& \multicolumn{2}{c|}{ST-GGS}
& \multicolumn{2}{c|}{ST-GGS+KCL}
& \multicolumn{3}{c}{T} \\

&
& MAE  & $R^2$
& MAE  & $R^2$
& MAE  & $R^2$ & Time
& MAE  & $R^2$
& MAE  & $R^2$
& MAE  & $R^2$ & Time \\
\midrule

\multirow{4}{*}{Load}
& 6
& 2.262 & 0.974
& 2.298 & 0.973
& 1.671 & 0.984 & 151.8
& 0.741 & 0.990
& 0.617 & 0.993
& 0.462 & 0.996 & 320.1 \\

& 12
& 2.622 & 0.966
& 2.698 & 0.964
& 2.002 & 0.975 & 148.0
& 0.783 & 0.989
& 0.695 & 0.991
& 0.568 & 0.993 & 332.0 \\

& 24
& 3.068 & 0.952
& 2.955 & 0.954
& 2.616 & 0.960 & 125.4
& 0.946 & 0.984
& 0.778 & 0.988
& 0.744 & 0.989 & 343.3 \\

& 48
& 3.556 & 0.935
& 3.464 & 0.935
& 3.159 & 0.939 & 161.0
& 0.967 & 0.983
& 0.831 & 0.986
& 0.798 & 0.987 & 288.7 \\

\midrule

\multirow{4}{*}{PV Gen.}
& 6
& 0.725 & 0.905
& 0.635 & 0.926
& 0.500 & 0.950 & 12.4
& 1.611 & 0.861
& 1.732 & 0.839
& 1.015 & 0.904 & 44.2 \\

& 12
& 0.712 & 0.909
& 0.639 & 0.930
& 0.615 & 0.931 & 12.7
& 1.631 & 0.860
& 1.753 & 0.837
& 1.073 & 0.900 & 44.4 \\

& 24
& 0.759 & 0.901
& 0.639 & 0.930
& 0.840 & 0.906 & 6.4
& 1.851 & 0.821
& 1.929 & 0.812
& 1.428 & 0.845 & 41.1 \\

& 48
& 0.781 & 0.891
& 0.677 & 0.922
& 0.829 & 0.905 & 13.5
& 1.925 & 0.801
& 1.898 & 0.811
& 1.403 & 0.825 & 37.9 \\

\midrule

\multirow{4}{*}{Wind Gen.}
& 6
& 26.399 & 0.643
& 24.732 & 0.699
& 20.875 & 0.750 & --
& 14.361 & 0.669
& 14.506 & 0.708
& 13.814 & 0.702 & -- \\

& 12
& 32.649 & 0.463
& 29.919 & 0.575
& 28.361 & 0.590 & --
& 18.065 & 0.523
& 18.405 & 0.573
& 18.449 & 0.566 & -- \\

& 24
& 36.073 & 0.346
& 33.579 & 0.462
& 34.964 & 0.430 & --
& 21.328 & 0.411
& 22.083 & 0.447
& 21.432 & 0.454 & -- \\

& 48
& 36.914 & 0.346
& 35.811 & 0.430
& 37.207 & 0.395 & --
& 23.779 & 0.352
& 24.074 & 0.377
& 23.355 & 0.406 & -- \\

\midrule
\multicolumn{2}{c|}{\textbf{Total train time (min)}}
& \multicolumn{2}{c|}{\textbf{110.7}}
& \multicolumn{2}{c|}{\textbf{110.8}}
& \multicolumn{3}{c|}{\textbf{631.2}}
& \multicolumn{2}{c|}{\textbf{478.7}}
& \multicolumn{2}{c|}{\textbf{485.2}}
& \multicolumn{3}{c}{\textbf{1451.7}}\\

\bottomrule
\end{tabular}%
}

\vspace{2pt}
\begin{minipage}{\linewidth}
\scriptsize
MAE (MW), averaged over test windows, elements and forecast steps; $R^2$ pooled across elements. Both generators share one T model, so its time is listed just once (under PV).
\end{minipage}
\end{table}

\paragraph{State estimation task} For the SE task (see Table \ref{tab:state_estimation}), we evaluate  direct prediction of $V_m$ and $\Delta\theta$ (SE) and an impute-solve pipeline, where missing bus injections are first recovered using the proposed model and then passed to the AC power flow solver (Imp.\ $\rightarrow$ PF). We evaluated the jointly-trained heads used for the loss during training, and probe heads trained from scratch using representations from the frozen backbone. The KCL term helps the most when combined with the probe head. The impute-solve pipeline is the only configuration that can ensure physical feasibility, as the KCL loss is only a soft training constraint and it is insufficient to generate feasible states directly. 

\begin{table*}[h]
\centering
\caption{Performance on the SE downstream task under partial observability}
\label{tab:state_estimation}
\vspace{4pt}
\tiny
\setlength{\tabcolsep}{2.5pt}
\begin{tabular}{cc|c|cc|cc|cc|cc|c}
\toprule
\multirow{2}{*}{Dataset}
& \multirow{2}{*}{Hidden}
& \multirow{2}{*}{Metric}
& \multicolumn{2}{c|}{SE}
& \multicolumn{2}{c|}{SE(P)}
& \multicolumn{2}{c|}{Imp. $\rightarrow$ PF}
& \multicolumn{2}{c|}{Imp.(P) $\rightarrow$ PF}
& \multicolumn{1}{c}{Mean $\rightarrow$ PF} \\
&
&
& ST-GGS & +KCL
& ST-GGS & +KCL
& ST-GGS & +KCL
& ST-GGS & +KCL
& Mean \\
\midrule
\multirow{9}{*}{ACTIVSg2k}
& \multirow{3}{*}{0\%}
& Imp. MAE
& -- & --
& -- & --
& -- & --
& -- & --
& -- \\
&
& $V_m$
& 0.0095 & 0.0125
& 0.0086 & 0.0120
& -- & --
& -- & --
& -- \\
&
& $\Delta\theta$
& 0.4302 & 0.3778
& 0.3587 & 0.3092
& -- & --
& -- & --
& -- \\
\cmidrule(lr){2-12}
& \multirow{3}{*}{50\%}
& Imp. MAE
& -- & --
& -- & --
& 2.2630 & 2.6830
& 1.6470 & 1.4770
& 4.2050 \\
&
& $V_m$
& 0.0101 & 0.0128
& 0.0091 & 0.0148
& 0.0020 & 0.0028
& 0.0014 & 0.0012
& 0.0053 \\
&
& $\Delta\theta$
& 0.4620 & 0.4105
& 0.3944 & 0.3622
& 0.0681 & 0.0913
& 0.0513 & 0.0433
& 0.1658 \\
\cmidrule(lr){2-12}
& \multirow{3}{*}{100\%}
& Imp. MAE
& -- & --
& -- & --
& 3.0300 & 3.9860
& 4.3250 & 2.2450
& 4.2250 \\
&
& $V_m$
& 0.0112 & 0.0129
& 0.0099 & 0.0178
& 0.0072 & 0.0113
& 0.0127 & 0.0039
& 0.0112 \\
&
& $\Delta\theta$
& 0.5071 & 0.4557
& 0.4478 & 0.4362
& 0.2204 & 0.3225
& 0.3646 & 0.1327
& 0.3348 \\
\midrule
\multirow{9}{*}{ACTIVSg10k}
& \multirow{3}{*}{0\%}
& Imp. MAE
& -- & --
& -- & --
& -- & --
& -- & --
& -- \\
&
& $V_m$
& 0.0056 & 0.0145
& 0.0064 & 0.0099
& -- & --
& -- & --
& -- \\
&
& $\Delta\theta$
& 0.2408 & 0.3264
& 0.2032 & 0.2597
& -- & --
& -- & --
& -- \\
\cmidrule(lr){2-12}
& \multirow{3}{*}{50\%}
& Imp. MAE
& -- & --
& -- & --
& 0.5463 & 0.5489
& 0.3741 & 0.3204
& 2.4210 \\
&
& $V_m$
& 0.0045 & 0.0139
& 0.0063 & 0.0100
& 0.0004 & 0.0006
& 0.0004 & 0.0003
& 0.0029 \\
&
& $\Delta\theta$
& 0.2255 & 0.3224
& 0.2044 & 0.2519
& 0.0166 & 0.0231
& 0.0155 & 0.0132
& 0.1160 \\
\cmidrule(lr){2-12}
& \multirow{3}{*}{100\%}
& Imp. MAE
& -- & --
& -- & --
& 1.8180 & 1.7730
& 1.3560 & 0.5461
& 2.4830 \\
&
& $V_m$
& 0.0037 & 0.0112
& 0.0066 & 0.0094
& 0.0052 & 0.0052
& 0.0031 & 0.0011
& 0.0116 \\
&
& $\Delta\theta$
& 0.2154 & 0.3011
& 0.2068 & 0.2395
& 0.1770 & 0.1752
& 0.1209 & 0.0464
& 0.3562 \\
\bottomrule
\end{tabular}

\vspace{2pt}
\begin{minipage}{\linewidth}
\scriptsize
$*\rightarrow$PF: model $*$ imputes hidden loads before the AC power flow solver; (P): new probe heads on the frozen backbone; Imp.\ MAE (MW); $V_m$ MAE in p.u.; $\Delta\theta$ MAE in degrees over all branches.

\end{minipage}
\end{table*}
\paragraph{Transferability across topologies} For zero-shot transfer across topologies (see Table \ref{tab:zero_shot_transfer}) the forecasting MAE degrades 0.07–22\% when transferring from ACTIVSg10k to ACTIVSg2000, but is considerably larger (18–120\%) in the reverse direction. 
This may indicate that topological diversity during training helps generalization, but confirming it requires training on more varied grids. The KCL term helps the representation for the generators, reducing the transfer degradation in both directions, but increases it for load. $\Delta$MAE was computed relative to the corresponding model trained natively on the target grid computed on 24\,h stride test windows.

\begin{table}[h]
\centering
\caption{Zero-shot transfer performance at $H=48$ 
}
\label{tab:zero_shot_transfer}

\scriptsize
\setlength{\tabcolsep}{1.5pt}

\begin{tabular}{c|ccc|ccc|ccc|ccc}
\toprule
\multirow{3}{*}{Grid el.}
& \multicolumn{6}{c|}{ACTIVSg10k$\rightarrow$ACTIVSg2k}
& \multicolumn{6}{c}{ACTIVSg2k$\rightarrow$ACTIVSg10k} \\

\cmidrule(lr){2-7}
\cmidrule(lr){8-13}

& \multicolumn{3}{c|}{ST-GGS}
& \multicolumn{3}{c|}{ST-GGS+KCL}
& \multicolumn{3}{c|}{ST-GGS}
& \multicolumn{3}{c}{ST-GGS+KCL} \\

& MAE & $R^2$ & $\Delta$MAE
& MAE & $R^2$ & $\Delta$MAE
& MAE & $R^2$ & $\Delta$MAE
& MAE & $R^2$ & $\Delta$MAE \\
\midrule

Load
& 4.019 & 0.911 & +0.476
& 4.228 & 0.909 & +0.770
& 1.805 & 0.942 & +0.840
& 1.833 & 0.940 & +0.999 \\

Gen.
& 30.345 & 0.519 & +0.105
& 30.139 & 0.546 & +0.022
& 14.421 & 0.153 & +3.900
& 12.386 & 0.340 & +1.861 \\

\bottomrule
\end{tabular}
\end{table}


\section{Conclusions}
\label{others}

The results indicate that a single ST-GGS model can jointly support forecasting, imputation, and SE, suggesting the potential of spatio-temporal tokens as a general representation for power grids. Even with the KCL term, the direct SE head does not guarantee physical feasibility of the solution, while the impute-solve pipeline, which passes the recovered state to an explicit AC power flow solver, gives a feasible state whenever the solve converges. The resulting benefits depend on the task, with specialized methods remaining stronger for forecasting. Zero-shot transfer further indicates that the learned representations can be applied across grid sizes and topologies, but their quality varies by element type and direction. This evidence is limited to the evaluated grids, and training on larger and more diverse collections of grids could further improve the generality and transferability of the learned representations. Future work includes evaluating the representations on additional downstream tasks, whilst ensuring physical feasibility.

\begin{ack}
The work presented is based on research conducted within the framework of the AI.grids initiative and by the Horizon Europe European Commission project EnerTEF (Grant Agreement No. 101172887). The authors would like to thank CRESYM and all the AI.grids consortium partners for their fruitful discussions, remarks and observations. The content of the paper is the sole responsibility of its authors and does not necessarily reflect the views of the EC.
This work was also supported by the project “Romanian Hub for Artificial Intelligence-HRIA”, Smart Growth, Digitization and Financial Instruments Program, MySMIS, Romania no. 334906.
\end{ack}

\section*{References}


{
\small

[1] Papaioannou, C.\ \& Tsantilas, I.\ \& Giannakakos, D.\ \& Michalakopoulos, V.\ \& Pelekis, S.\ \& Marinakis, V.\ \& ... \& Sarmas, E.\ (2026) MxGPS: Multiplex Graph Transformers for a Power Grid Foundation Model. {\it arXiv preprint arXiv:2607.13763}.

[2] Liao, W.\ \& Bak-Jensen, B.\ \& Pillai, J. R.\ \& Wang, Y.\ \& Wang, Y.\ (2021) A review of graph neural networks and their applications in power systems. {\it Journal of Modern Power Systems and Clean Energy}, 10(2), pp.\ 345--360.

[3] Hamilton, W. L.\ \& Ying, Z.\ \& Leskovec, J.\ (2017) Inductive representation learning on large graphs. {\it Advances in Neural Information Processing Systems}, 30, pp.\ 1024–1034.

[4] Gilmer, J.\ \& Schoenholz, S. S.\ \& Riley, P. F.\ \& Vinyals, O.\ \& Dahl, G. E.\ (2017) Neural message passing for quantum chemistry. {\it Proceedings of the 34th International Conference on Machine Learning}, 70, pp.\ 1263–1272.

[5] Li, H.\ \& Yeo, J. H.\ \& Bornsheuer, A. L.\ \& Overbye, T. J.\ (2021) The creation and validation of load time series for synthetic electric power systems. {\it IEEE Transactions on Power Systems}, 36(2), pp.\ 961–969.

[6] Birchfield, A. B.\ \& Xu, T.\ \& Gegner, K. M.\ \& Shetye, K. S.\ \& Overbye, T. J.\ (2017) Grid structural characteristics as validation criteria for synthetic networks. {\it IEEE Transactions on Power Systems}, 32(4), pp.\ 3258–3265.

[7] Thurner, L.\ \& Scheidler, A.\ \& Schäfer, F.\ \& Menke, J. H.\ \& Dollichon, J.\ \& Meier, F.\ \& Meinecke, S.\ \& Braun, M.\ (2018) pandapower-an open-source Python tool for convenient modeling, analysis, and optimization of electric power systems. {\it IEEE Transactions on Power Systems}, 33(6), pp.\ 6510–6521.



}


\appendix

\section{Technical appendices and supplementary material}

\begin{figure}[h]
    \centering
    \includegraphics[width=0.8\linewidth, trim=0 7.5cm 0 7.5cm, clip]{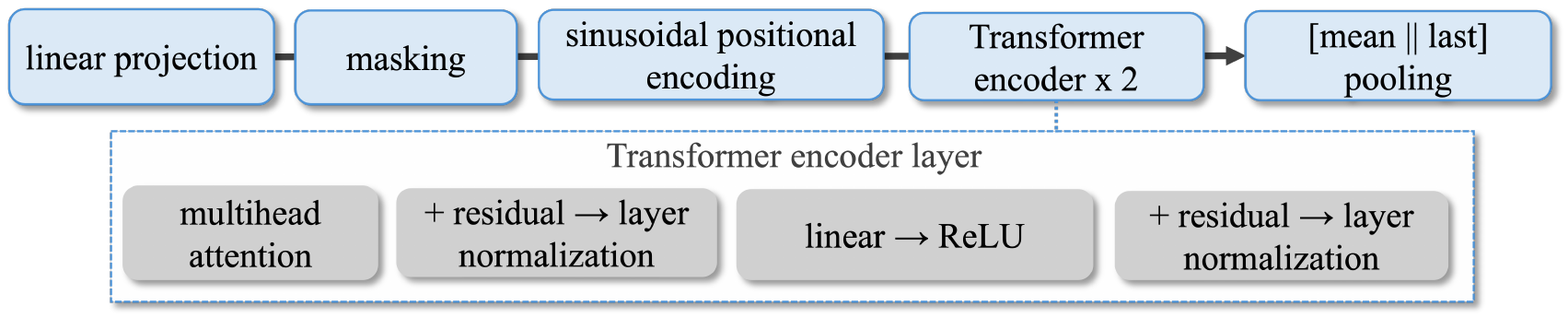}
    \caption{Temporal encoder detailed architecture}
    \label{fig:temporal_enc}
\end{figure}

\begin{figure}[h]
    \centering
    \includegraphics[width=0.8\linewidth, trim=0 7.5cm 0 7.5cm, clip]{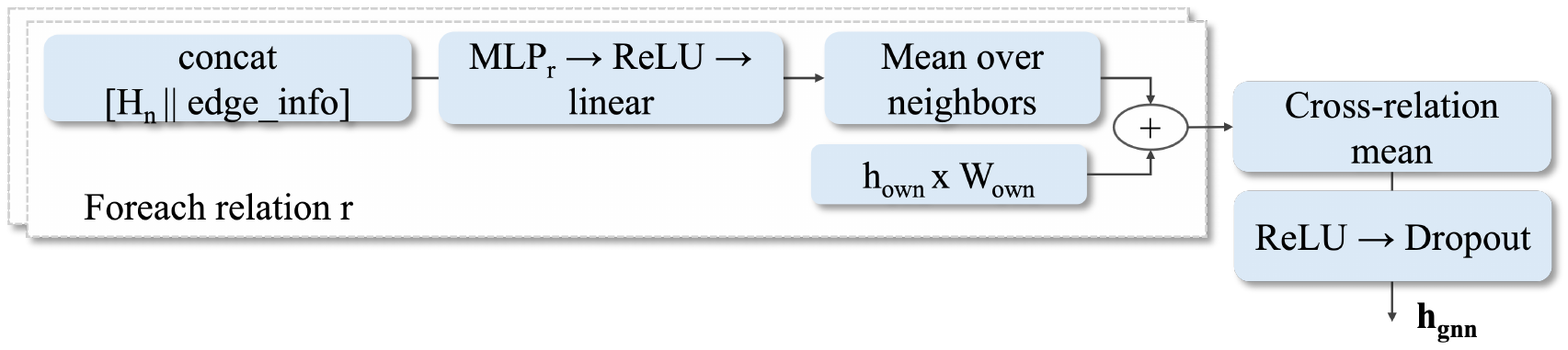}
    \caption{HeteroConv layer architecture}
    \label{fig:heteroconv}
\end{figure}

Figures~\ref{fig:temporal_enc} and~\ref{fig:heteroconv} detail the two stages of the main architecture. The temporal encoder produces each element's own representation $\mathbf{h}_{\text{own}}$ from its measurement history, and the HeteroConv layer aggregates relation-specific messages from neighbors.

Table~\ref{tab:model_config} summarizes the architecture and training configuration of ST-GGS used for the experiments. The model combines a per-element type temporal transformer encoder with two layers of heterogeneous GraphSAGE message passing. Temporal measurements are complemented by static attributes expressed in physical units, calendar information, and graph context derived from electrical and geographic relations. The resulting representation includes the element’s own encoding through a skip connection while incorporating information propagated from its neighborhood. ST-GGS is jointly optimized for SE, forecasting, masked reconstruction, and static and dynamic contrastive objectives. 

\begin{table}[h]
\centering
\caption{ST-GGS model architecture and training configuration}
\label{tab:model_config}
\small
\begin{tabular}{p{0.30\columnwidth} p{0.65\columnwidth}}
\toprule
\textbf{Component} & \textbf{Configuration} \\
\midrule

Backbone &
Heterogeneous GraphSAGE, $K=2$ layers, dropout $0.1$ \\

Edge-type aggregation &
Mean \\

Edge attributes &
Enabled; parallel line edges merged into one symmetric type \\

Skip connection &
Node encoding concatenated with the post-GNN embedding \\

Geographic edges &
$k=4$ nearest same-type peers by Haversine distance; coordinates used to construct edges \\

Temporal encoder &
Transformer (for each node type): $d_{\mathrm{model}}=32$, $4$ heads, $2$ layers, FFN dimension $64$, sinusoidal positional embeddings, mean+last pooling \\

Calendar features &
Hour-of-day, day-of-week, and day-of-year sine/cosine encodings \\

Static node features &
Physical-unit tokenization using $\log(1+x)$, without dataset-specific normalization; load: $P$, $Q$, base kV; generator: $P_{\min}$, $P_{\max}$, ramp (cost and redispatchable are constant for these datasets). \\

Lookback / horizon &
${L=168}$ h, $H\in\{6,12,24,48\}$ h; maximum $L=168$ h, $H=48$ h \\

Masked reconstruction &
Whole-node masking ($p=0.15$) or span masking (12 h, $\approx15\%$ of $L$); weight $1.0$ \\

Forecasting &
MSE loss; weight $1.0$ \\

Static contrastive &
Category-prototype objective; weight $0.1$, projection dim.\ $32$, temperature $0.1$; max.\ pairs/category $32$ (2k) / $48$ (10k) \\

Dynamic contrastive &
Correlation-based InfoNCE; weight $0.1$, projection dim.\ $32$, temperature $0.1$; $k=16$ (2k) / $24$ (10k) candidates \\

Optimizer &
AdamW, learning rate $10^{-3}$, weight decay $0$ \\

Training &
epochs = 100;  batch\_size = 16 (2k), 4 (10k); best validation-loss checkpoint \\

\bottomrule
\end{tabular}
\end{table}

The configuration of the transformer specialists used for the forecasting performance comparison is presented in Table \ref{tab:transformer_config}. The models are encoder-only transformers followed by a direct, non-autoregressive prediction head. To ensure fair comparison, the transformer models use the same data splits, test windows, and scaling as ST-GGS. Individual specialist models are trained for each evaluated forecasting horizon and element type. More specifically, for each horizon $H$, one model is trained for all loads and one for all generators (PV and wind). Each training sample is a single element's sequence over the lookback window, so one epoch covers every (element, window) pair. The number of epochs was set by validation convergence in preliminary runs as follows: 15 (ACTIVSg2000) and 12 (ACTIVSg10k) for $H\in\{6,12,24\}$, and 30 for $H=48$.
The reported training times include training and per-epoch validation on the same GPU as ST-GGS. 

\begin{table}[h]
\centering
\caption{Transformer baseline architecture and training configuration}
\label{tab:transformer_config}
\small
\begin{tabular}{p{0.30\columnwidth} p{0.65\columnwidth}}
\toprule
\textbf{Component} & \textbf{Configuration} \\
\midrule

Architecture &
Encoder-only transformer with linear input projection, sinusoidal positional encoding, $2$ encoder layers, last-timestep pooling, and a two-layer MLP prediction head; all $H$ steps predicted directly \\

Transformer &
$d_{\mathrm{model}}=32$, $4$ attention heads, $2$ layers, FFN dimension $64$, dropout $0.1$ \\

Input &
Timeseries Load: $(P,Q)$; generator: ($P$, capacity factor). Shared weights within each node type \\

Lookback &
$L=168$ h \\

Prediction horizon&
Direct, prediction of the complete $H$-step horizon \\

Optimizer &
Adam, learning rate $10^{-3}$ \\

Loss &
MSE \\

Batch size &
$64$ \\

Checkpoint selection &
Best validation-loss checkpoint retained \\

Horizon specialists &
Separate models for $H\in\{6,12,24,48\}$ and element types \\

Data &
Same train/validation/test episodes as ST-GGS\\

\bottomrule
\end{tabular}
\end{table}


\newpage

\section*{Evaluation Checklist}

\begin{enumerate}

\item {\bf Physics feasibility}. For methods producing grid quantities: is feasibility reported under the full AC power-flow equations, not only the linearised DC approximation? Include constraint-violation statistics, not just aggregate error.
    \item[] Answer: \answerNA{}
    \item[] Justification: The model learns representations for grid elements that are evaluated for different downstream tasks. 
    
\item {\bf Out-of-distribution evaluation}. Is the method evaluated on at least one network topology, generation mix, or operating regime not seen in training?
    \item[] Answer:  \answerYes{} 
    \item[] Justification: The zero-shot transferability of the method is evaluated for the forecasting task (horizon H=48h) on a network topology not seen during training in both directions: a model trained on the smaller network (ACTIVSg2000) is transferred to the larger network (ACTIVSg10k) and a model trained on the larger network (ACTIVSg10k) is transferred zero-shot to the smaller network (ACTIVSg2000) with the results reported in Table \ref{tab:zero_shot_transfer}

\item {\bf Failure modes}. Are failure cases reported alongside aggregate metrics – worst-case behaviour, tail statistics, or qualitative examples?
    \item[] Answer: \answerYes{} 
    \item[] Justification: Failure cases in forecasting are discussed in section \ref{res_discussion}, in comparison with a transformer model (Table \ref{tab:forecasting_horizons}). For the transferability task, performance is reported  along with the corresponding delta increase relative to the model trained on the target dataset (Table \ref{tab:zero_shot_transfer}), showing that the transfer from the smaller topology (ACTIVSg2000) to the larger topology (ACTIVSg10k) has greater performance degradation than the transfer in the reverse direction. 
\item {\bf System-level effect} (where applicable). For components inside a larger system, is the down
stream effect reported, not only standalone accuracy?
    \item[] Answer: \answerNA{} 
    \item[] Justification: The proposed method is a representation model. It is not a component of a larger operational system whose end-to-end impact needs to be measured.
  
\item {\bf Data and code}. Will code and data be made available (anonymously at submission, or on acceptance)? A clear release plan is sufficient. Proprietary code or restricted datasets are acceptable: state clearly what cannot be released and why, and describe what can be shared (aggregate metrics, synthetic surrogates, algorithm details).
    \item[] Answer: \answerYes{} 
    \item[] Justification: Code will be made available at \url{https://github.com/DSRL-research/ST-GGS}. The ACTIVSg2000 and ACTIVSg10k datasets are publicly available [5,6].

\end{enumerate}

\end{document}